\pdfoutput=1
\documentclass{article}

\usepackage[preprint,nonatbib]{neurips_2024}

\usepackage[utf8]{inputenc}
\usepackage[T1]{fontenc}
\usepackage{url}
\usepackage{booktabs}
\usepackage{amsfonts}
\usepackage{amsmath}
\usepackage{amssymb}
\usepackage{amsthm}
\usepackage{nicefrac}
\usepackage{microtype}
\usepackage{xcolor}
\usepackage{algorithm}
\usepackage{algpseudocode}
\usepackage{listings}
\usepackage{tikz}
\usepackage{graphicx}
\usepackage{hyperref}
\hypersetup{colorlinks=true,linkcolor=black,citecolor=blue!55!black,urlcolor=blue!55!black,
  pdftitle={CREMA: Stable RL in LLMs without importance ratios or router replay},pdfauthor={Laurence Aitchison}}
\makeatletter
\renewcommand{\@noticestring}{Preprint.}
\makeatother
\newcommand{\Q}{\mathrm{Q}}
\newcommand{\base}{\mathrm{B}}
\newcommand{\PP}{\mathrm{P}}
\newcommand{\E}{\mathrm{E}}
\newcommand{\KL}{\mathrm{D}_{\mathrm{KL}}}

\newcommand{\Qt}{\Q_\theta}
\newcommand{\Qs}{\Q^*}

\newcommand{\keybox}[1]{\begin{center}\fbox{\begin{minipage}{0.92\linewidth}#1\end{minipage}}\end{center}}

\newtheorem{proposition}{Proposition}

\title{CREMA: Stable RL in LLMs without importance ratios or router replay}

\author{Laurence Aitchison\\Mistral AI\\\texttt{laurence.aitchison@mistral.ai}}

\begin{document}

\maketitle

\begin{abstract}
In LLM RL, trainer/generator mismatch and staleness causes a loss of performance and often complete collapse of RL runs.
Here, we investigate how to stabilise RL without two common tricks: importance ratios and router replay.
We find that if we have three different policies: trainer, a fixed generator, and a fixed reference, and train using score-centering with a token-level KL penalty to a fixed reference, then the trained distribution converges to a fixed, known target distribution, formed by tilting the reference policy towards the action-value for the generator.
We therefore consider an asynchronous variant of this algorithm, in which the reference is formed by an EMA of the trainer, and the generator is updated periodically.
We call our recipe CREMA (Score-\textbf{C}entred \textbf{R}EINFORCE with KL-to-\textbf{EMA}).
On a six-family Reasoning Gym mix with Mistral 5 Nano, CREMA trains smoothly to $93.2\pm0.7\%$ held-out Pass@1 ($96.7\%$ terminated normally) over $200$ steps, and $91.0\pm0.8\%$ without the KL baseline.
In the same setting, removing either component breaks stability: score centring alone drops to $63.5\pm1.6\%$ ($79.4\%$ terminated), REINFORCE with KL but no score centring collapses to $1.4\%$ by step $96$, plain REINFORCE collapses to $0.0\%$, and CISPO with router replay degrades to $47.1\pm1.6\%$ ($73.7\%$ terminated).
\end{abstract}

\section{Introduction}
\label{sec:intro}

In LLM RL, the responses we train on never quite come from the policy we're updating.
The generator is a few optimiser steps stale, runs at a different precision, and, for mixture-of-experts (MoE) models, can even route tokens to different experts.
PPO~\cite{1707.06347} and CISPO~\cite{2506.13585} use per-token importance ratios and clip them to limit large updates.
For MoE models, router replay~\cite{2510.11370} also requires recording the experts used for each token and sending those choices to the trainer.
We'd like to learn from an older generator's responses without either of these corrections.

We combine score centring~\cite{2609.20807} with a token-level KL penalty.
In CREMA, the reference for the KL penalty is an exponential moving average (EMA) of the trainer's weights.
The key is to centre the score multiplying the \emph{whole} update, KL penalty included.
The resulting update has a simple interpretation.
For a fixed generator and reference, the expected update is the negative gradient of a loss proportional to the variance of the log importance weights between the policy and a target distribution, averaged over training prefixes.
The target is the reference policy tilted towards tokens after which the generator does well.
The generator's next-token probabilities weight the variance. If the policy can fit all the targets, changing these weights while keeping full support and holding the targets fixed leaves the optimum unchanged.
A separate reference lets us choose how quickly the anchor moves, independently of how often we refresh the generator (Sec.~\ref{sec:related}).

\section{Background}
\label{sec:background}

Write $h$ for the prefix (the prompt and the response so far), $a$ for the next token, and $r$ for the reward at the end of the response.
In the analysis we sample $K\geq 2$ independent responses to each prompt and write $\bar r$ for the mean reward of the other $K-1$ responses.
Section~\ref{sec:experiments} describes the group mean used in training.
We're training the policy, $\Qt$, with a KL penalty of strength $\lambda>0$ towards a reference, $\PP$.
Write
\begin{align}
 \delta_\theta(h,a)=\log\frac{\Qt(a|h)}{\PP(a|h)},\qquad
 g_\theta(h,a)=\nabla_\theta\log\Qt(a|h),
\end{align}
for the log-ratio and the score, and $\Delta\theta$ for one token's contribution to the update (before we multiply by the learning rate).

\paragraph{Token-level KL penalties.}
One way to implement a local KL penalty is to add $\lambda\delta_\theta^2/2$ to the loss at each sampled token (often called K2).
Differentiating gives $\lambda\delta_\theta g_\theta$, so REINFORCE with a mean-reward baseline and a KL penalty is
\begin{align}
 \label{eq:full}
 \Delta\theta=\big(r-\bar r-\lambda\delta_\theta(h,a)\big)\,g_\theta(h,a).
\end{align}
If $\Qt$ picked the token, the KL part is an unbiased estimate of the gradient of the KL between the two next-token distributions at $h$,
\begin{align}
 \label{eq:klgrad}
 \nabla_\theta\KL(\Qt(\cdot|h)\|\PP(\cdot|h))=\E_{\Qt}[(\delta_\theta+1)g_\theta]=\E_{\Qt}[\delta_\theta g_\theta],
\end{align}
where the $+1$ goes because the score has mean zero, $\E_{\Qt}[g_\theta]=\nabla_\theta\sum_a\Qt(a|h)=0$.
The penalty is local: the KL at a later token never directly reinforces an earlier choice.
Appendix~\ref{sec:two_kls} shows how putting the KL into the reward can encourage repetition loops.

\paragraph{Score centring.}
Now suppose the token was picked by a different model, the generator, $\base$.
The score need no longer have mean zero, so even a constant coefficient can induce an update.
Marek and Ryabinin~\cite{2609.20807} fix this by subtracting the mean score under the generator.
Write $c(h,a)$ for whatever multiplies the score (in plain REINFORCE, $c(h,a)=r-\bar r$),
\begin{align}
 \label{eq:centred_score}
 \Delta\theta=c(h,a)\big(g_\theta(h,a)-\bar g_\theta(h)\big),
 \qquad
 \bar g_\theta(h)=\sum_{a'}\base(a'|h)g_\theta(h,a').
\end{align}
Notice that $\bar g_\theta(h)$ is an expectation over the vocabulary at a single prefix, not over sampled responses.
So, if we've saved the generator's next-token probabilities, we can compute it exactly.
In fact, it's the gradient of $\sum_{a'}\base(a'|h)\log\Qt(a'|h)$, holding $\base$ fixed, so it only adds one term to the loss, with no extra samples.
As $g_\theta-\bar g_\theta$ has mean zero under $\base$, the expected update at a prefix is a covariance,
\begin{align}
 \label{eq:sc}
 \E[\Delta\theta\mid h]=\operatorname{Cov}_\base(c,g_\theta)=\E\big[(c-\E[c\mid h])\,g_\theta\mid h\big].
\end{align}
So score centring gives the same expected update as subtracting the conditional mean baseline at the prefix, without our having to learn it.
For the logits, $u$, at a prefix, the score is $e_a-\Qt$ (writing $\Qt$ and $\base$ for the vectors of next-token probabilities), its mean under the generator is $\base-\Qt$, and the centred score is $e_a-\base$.

\section{CREMA (Score-Centred REINFORCE with KL-to-EMA)}
\label{sec:method}

CREMA carefully and deliberately combines two known ingredients: a KL penalty to a reference formed by an EMA of the trainer weights, and score-centering,
\begin{align}
 \label{eq:proposal}
 \boxed{\Delta\theta=\Big[(r-\bar r)-\lambda\big(\delta_\theta(h,a)-\bar\delta_\theta(h)\big)\Big]\big(g_\theta(h,a)-\bar g_\theta(h)\big)},
\end{align}
where $\bar\delta_\theta(h)=\sum_{a'}\base(a'|h)\delta_\theta(h,a')$ is the mean log-ratio under the generator, held fixed when differentiating.
The coefficient has two baselines: the mean reward of the other responses, $\bar r$, and what we call the \emph{KL baseline}, $\lambda\bar\delta_\theta(h)$.
Neither depends on our own token, so, as the centred score has mean zero under $\base$, neither changes the expected update. They're there to reduce variance (Sec.~\ref{sec:kl_baseline}).
Note that there is no importance ratio.

What next-token distribution does this update favour?
We first define a target at each prefix, then show that the expected update is the negative gradient of a loss that vanishes exactly when the policy matches those targets.

\subsection{The target}
\label{sec:target}

Suppose the generator finishes the response after we pick $a$.
Its action values are
\begin{align}
 U_\base(h,a)=\E_{z\sim\base(\cdot|ha)}[r(haz)].
\end{align}
At a prefix, a natural goal is to choose the next-token distribution to maximise the expected reward, if the generator finishes the response, minus the KL penalty at that token,
\begin{align}
 \label{eq:objective}
 J_\base(\Qt)
 &=\sum_a \Qt(a|h)U_\base(h,a)-\lambda\KL\big(\Qt(\cdot|h)\|\PP(\cdot|h)\big) \nonumber\\
 &=\lambda\log Z_\base(h)-\lambda\KL\big(\Qt(\cdot|h)\|T_\base(\cdot|h)\big),
\end{align}
where
\begin{align}
 \label{eq:fp_target}
 T_\base(a|h)=\frac{\PP(a|h)e^{U_\base(h,a)/\lambda}}{Z_\base(h)},
 \qquad
 Z_\base(h)=\sum_{a'}\PP(a'|h)e^{U_\base(h,a')/\lambda}.
\end{align}
So the best next-token distribution is the target, $T_\base$: the reference, tilted towards tokens after which the generator does well.
Indeed, if $\Qt$ picked the token and $\base$ finished the response, the uncentred update, Eq.~\eqref{eq:full}, would be an unbiased estimate of $\nabla_\theta J_\base(\Qt)$ (using Eq.~\eqref{eq:klgrad}).

\subsection{The core result}
\label{sec:core}

Here, we show that the CREMA updates are the gradient of an objective that is minimal at the target distribution.
To define this objective, we consider importance weights.
At a prefix, the (unnormalised) importance weight of token $a$ is
\begin{align}
 w_\theta(h,a)=\frac{\PP(a|h)e^{U_\base(h,a)/\lambda}}{\Qt(a|h)}.
\end{align}
The core insight is that when the importance weights are the same for all $a$ at a fixed $h$, then the trainer distribution, $\Qt(a|h)$, is proportional to the unnormalized target distribution, $\PP(a|h)e^{U_\base(h,a)/\lambda}$.
Now look at the log weight,
\begin{align}
 \label{eq:s}
 \lambda\log w_\theta(h,a)=U_\base(h,a)-\lambda\delta_\theta(h,a)=\E[r-\lambda\delta_\theta\mid h,a].
\end{align}
Up to the baselines, which don't depend on $a$, it's the coefficient in Eq.~\eqref{eq:proposal}, averaged over the continuation.
So REINFORCE with a KL penalty multiplies each score by a noisy estimate of the log importance weight.
That suggests measuring the mismatch by how much the log weights vary under the generator,
\begin{align}
 \label{eq:L}
 \mathcal L(\theta)=\E_{h\sim\nu}\left[\frac{\lambda}{2}\operatorname{Var}_{a\sim\base(\cdot|h)}\big[\log w_\theta(h,a)\big]\right],
\end{align}
where $\nu$ is the distribution over the prefixes we train on.

\keybox{
\begin{proposition}
\label{prop:sgd}
Fix the prefix distribution $\nu$, the reference $\PP$ and the generator $\base$.
Assume that $\PP$ and $\base$ have full support at each training prefix.
For any differentiable, strictly positive policy $\Qt$, the expected update in Eq.~\eqref{eq:proposal} satisfies
\begin{align*}
 \E[\Delta\theta]=-\nabla_\theta\mathcal L(\theta).
\end{align*}
The loss is zero if and only if $\Qt(\cdot|h)=T_\base(\cdot|h)$ at every $h$ with $\nu(h)>0$.
If the policy class can represent these targets simultaneously, the policies that match them are precisely the global minimisers.
\end{proposition}}

\begin{proof}
Fix a prefix, $h$, and write $s_\theta(h,a)=\lambda\log w_\theta(h,a)$.

\emph{The expected update is a covariance.}
Once we know $h$ and $a$, both $g_\theta$ and $\bar g_\theta$ are fixed.
So we can average over the continuation, and over the other responses to the same prompt, first.
The other responses are independent of our own given the prompt, so $\E[\bar r\mid h,a]$ is a constant, $\bar\beta(h)$, and $\bar\delta_\theta(h)$ doesn't depend on $a$, so this replaces the coefficient by $s_\theta-\bar\beta(h)+\lambda\bar\delta_\theta(h)$ (Eq.~\eqref{eq:s}).
As $\E_\base[g_\theta-\bar g_\theta]=0$, the constants drop out, and, as $\bar g_\theta=\E_\base[g_\theta]$,
\begin{align}
 \E[\Delta\theta\mid h]
 =\E_{a\sim\base}\big[s_\theta\,(g_\theta-\bar g_\theta)\big]
 =\E_{a\sim\base}\big[(s_\theta-\E_\base[s_\theta])(g_\theta-\bar g_\theta)\big]
 =\operatorname{Cov}_\base(s_\theta,g_\theta),
\end{align}
where in the middle step we subtracted $\E_\base[s_\theta]\,\E_\base[g_\theta-\bar g_\theta]=0$.

\emph{The gradient of the variance is the same covariance.}
Write $\bar s_\theta=\E_\base[s_\theta]$.
As $\base$ doesn't depend on $\theta$, we can differentiate inside the sum,
\begin{align}
 \nabla_\theta\operatorname{Var}_\base[s_\theta]
 &=\nabla_\theta\sum_a\base(a|h)\big(s_\theta-\bar s_\theta\big)^2 \nonumber\\
 &=2\sum_a\base(a|h)\big(s_\theta-\bar s_\theta\big)\big(\nabla_\theta s_\theta-\nabla_\theta\bar s_\theta\big)
 =2\operatorname{Cov}_\base(s_\theta,\nabla_\theta s_\theta),
\end{align}
where the $\nabla_\theta\bar s_\theta$ term vanishes because $\sum_a\base(a|h)(s_\theta-\bar s_\theta)=0$.
Neither $U_\base$ nor $\PP$ depends on $\theta$, so $\nabla_\theta s_\theta=-\lambda\nabla_\theta\log\Qt(a|h)=-\lambda g_\theta$, and
\begin{align}
 \nabla_\theta\frac{\lambda}{2}\operatorname{Var}_\base[\log w_\theta]
 &=\nabla_\theta\frac{1}{2\lambda}\operatorname{Var}_\base[s_\theta] \nonumber\\
 &=\frac{1}{\lambda}\operatorname{Cov}_\base(s_\theta,-\lambda g_\theta)
 =-\operatorname{Cov}_\base(s_\theta,g_\theta)
 =-\E[\Delta\theta\mid h].
\end{align}

\emph{Average over prefixes.}
$\nu$ doesn't depend on $\theta$ either, so averaging over $h\sim\nu$ gives $\E[\Delta\theta]=-\nabla_\theta\mathcal L(\theta)$.

For the second claim, $\mathcal L\geq0$, with equality exactly when $\operatorname{Var}_\base[\log w_\theta(h,\cdot)]=0$ at every prefix with $\nu(h)>0$.
As $\base(\cdot|h)$ has full support, that means every weight at $h$ takes the same value, $c(h)$, so $\Qt(a|h)=\PP(a|h)e^{U_\base(h,a)/\lambda}/c(h)$.
Summing over $a$, $\Qt$ normalises only if $c(h)=Z_\base(h)$, so $\Qt(\cdot|h)=T_\base(\cdot|h)$.
Conversely, if $\Qt(\cdot|h)=T_\base(\cdot|h)$, every weight at $h$ equals $Z_\base(h)$, and the variance is zero.
\end{proof}

This is the sense in which the update is off-policy.
We can sample from a fixed generator different from the policy we're updating and obtain an unbiased gradient of Eq.~\eqref{eq:L} with one continuation per token.
In training, refreshing the generator or updating the EMA reference changes the objective.
Proposition~\ref{prop:sgd} applies with both held fixed for the update. It gives no convergence guarantee across refreshes.
(On-policy, with $\base=\Qt$ at the current parameters, $\operatorname{Cov}_{\Qt}(s_\theta,g_\theta)$ is just $\nabla_\theta J_\base(\Qt)$, so we recover the usual reverse-KL gradient.)

\section{Why the baselines?}
\label{sec:kl_baseline}

Score centring gives the same expected update as subtracting the conditional mean of the coefficient (Eq.~\eqref{eq:sc}).
But it doesn't give the same variance, so it's still worth subtracting a good baseline.
Before subtracting any baselines, the coefficient is $r-\lambda\delta_\theta$, so its conditional mean at a prefix is
\begin{align}
 b(h)=\E[r\mid h]-\lambda\bar\delta_\theta(h).
\end{align}
The first term is hard to estimate, as we'd need to know how likely we are to solve the puzzle from the current prefix.
As in ordinary REINFORCE, we use the mean reward of the other responses to the prompt, $\bar r$, instead.
But the second term, the KL baseline, can be computed directly from the generator's next-token probabilities that we already need for score centring.
Subtracting both centres the reward, the KL term and the score, as in Eq.~\eqref{eq:proposal}.

Why might this help?
At the target, $U_\base(h,a)-\lambda\delta_\theta(h,a)=\lambda\log Z_\base(h)$ for every token (Sec.~\ref{sec:core}).
With no baseline, this constant multiplies a centred score and contributes pure noise.
Subtracting the exact conditional mean removes it. If the reward is determined by $h$ and $a$, the stochastic gradient then vanishes at the target.
At the target, Eq.~\eqref{eq:proposal} leaves the coefficient $(r-U_\base(h,a))+(\E[r\mid h]-\bar r)$. These two terms are the noise in the reward and the error in $\bar r$ as an estimate of the expected reward from this prefix.

Subtracting $\bar r$ alone can make things worse.
At the target, the conditional mean of $r-\lambda\delta_\theta$ given $h,a$ is $\lambda\log Z_\base(h)$, while $\bar r$ estimates the expected reward from the prompt, which can be quite different.
Here's an example.
At the first token, a `good' token always gets the puzzle right and a `bad' one always gets it wrong.
The generator picks each with probability $1/2$, the reference picks the good one with probability $0.02$, $\lambda=0.25$, and the trainer is at the target.
With $K=16$, we measure variance by the trace of the covariance matrix of a single response's update to the two logits.
\begin{center}
\small
\begin{tabular}{lr}
\toprule
Baseline & Variance\\
\midrule
None & 0.0166\\
Leave-one-out reward mean, $\bar r$ & 0.0589\\
$\bar r$ and the KL baseline, Eq.~\eqref{eq:proposal} & 0.0083\\
Exact conditional mean, $b(h)$ & 0\\
\bottomrule
\end{tabular}
\end{center}
Variance reduction isn't guaranteed in general, but the KL baseline removes the part of the coefficient that we know is irrelevant.

The KL baseline can also help when we approximate the mean score from the generator's top few probabilities.
The resulting bias is proportional to the conditional mean of the coefficient (App.~\ref{sec:approx_sc}).
Using the exact KL baseline removes the KL contribution to that mean. In practice we approximate both means from the same top tokens, so this cancellation can be incomplete.

\section{Experiments}
\label{sec:experiments}

We train Mistral 5 Nano, a 512-expert MoE model. Generation runs in FP4 with vLLM and training in BF16/FP8 with FSDP.
We refresh the generator weights every $8$ optimiser steps (staleness $8$) and train with Muon at learning rate $9.6\times 10^{-6}$ ($4\times$ our standard $2.4\times 10^{-6}$ setting).

\paragraph{Task and evaluation.}
We use six puzzle families from Reasoning Gym~\cite{2505.24760} (v0.1.25), with equal weight on Largest Island, Maze, String Insertion, Binary Alternation, Cube Rotation and Path Star.
Each family contributes $1{,}536$ training prompts and $128$ held-out prompts.
We train for $200$ steps with $32$ groups of $8$ responses per minibatch and a $4{,}096$-token budget, keeping groups with identical rewards and using the inclusive group-mean advantage $r-\frac{1}{K}\sum_{j=1}^K r_j=\frac{K-1}{K}(r-\bar r)$ without further standardisation.
Proposition~\ref{prop:sgd} concerns the idealised update before these changes and the top-$32$ approximation.
We report one training run per configuration.
We sample two attempts per held-out prompt ($1{,}536$ attempts in total); a correct attempt must stop normally and give an exact match in the answer tag.
Pass@1 averages the fraction of correct attempts per prompt.
Standard errors are across the $768$ held-out prompts, pairing the same prompts for differences; they quantify evaluation uncertainty and exclude variation between training runs.
We compute differences before rounding.

\paragraph{Methods.}
CISPO + RR uses importance ratios capped at $3$ and router replay (RR).
CREMA uses a local KL penalty ($\lambda=0.02$) against an EMA reference (decay $0.85$), with the KL baseline in Eq.~\eqref{eq:proposal} and no importance ratios or router replay.
Both methods use top-$32$ score centring (SC, App.~\ref{sec:approx_sc}).
We compare CREMA to the same update without the KL baseline and to the full $2\times 2$ ablation without importance ratios or router replay: score centring alone (SC only, $\lambda=0$), uncentred REINFORCE with the same local KL penalty (REINFORCE + KL), and plain REINFORCE with neither.

\begin{table}[ht]
  \centering
  \caption{Held-out Reasoning Gym results (\%) at learning rate $9.6\times 10^{-6}$ and staleness $8$. Errors are one standard error over $768$ prompts at the latest evaluated step (step $200$, except step $0$ for SFT and step $96$ for REINFORCE + KL). Terminated is the percentage of attempts that stopped normally with an end-of-sequence token at that step. RR denotes router replay; only CISPO uses importance ratios.}
  \label{tab:rg_4xlr}
  \small
  \setlength{\tabcolsep}{4pt}
  \begin{tabular}{lccccc}
    \toprule
    Method & $\lambda$ & P@1 (48) & P@1 (96) & P@1 (200) & Terminated\\
    \midrule
    SFT model (step 0) & -- & -- & -- & $35.0\pm1.4$ & 99.0\\
    \midrule
    CREMA & 0.02 & 85.5 & 90.0 & $93.2\pm0.7$ & 96.7\\
    CREMA (no KL baseline) & 0.02 & 84.2 & 89.2 & $91.0\pm0.8$ & 98.7\\
    \midrule
    CISPO + RR & 0 & 81.8 & 53.3 & $47.1\pm1.6$ & 73.7\\
    SC only & 0 & 58.3 & 70.8 & $63.5\pm1.6$ & 79.4\\
    REINFORCE + KL (no SC) & 0.02 & 18.8 & $1.4\pm0.3$ & -- & 8.0\\
    REINFORCE (no SC, no KL) & 0 & 0.1 & 0.0 & $0.0\pm0.0$ & 0.6\\
    \bottomrule
  \end{tabular}
\end{table}

\begin{figure}[ht]
  \centering
  \includegraphics[width=0.82\linewidth]{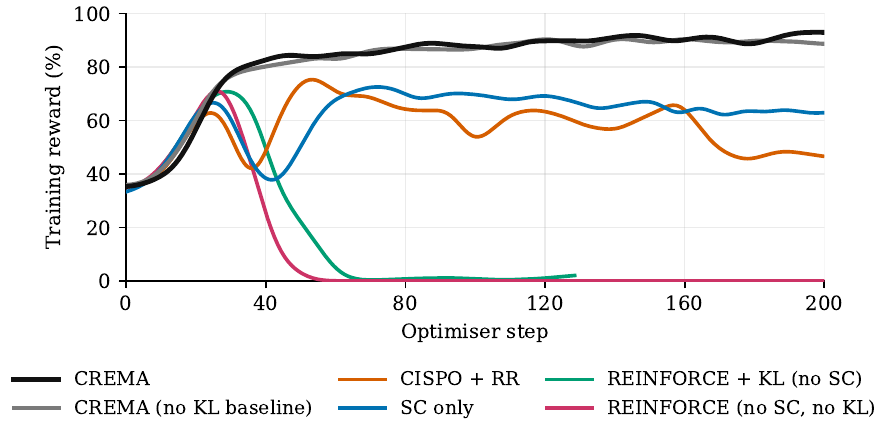}
  \caption{Unconditional training Pass@1 on the six-family Reasoning Gym mix over $200$ steps at learning rate $9.6\times 10^{-6}$ and staleness $8$, smoothed with a Gaussian kernel ($\sigma=4.5$ optimiser steps).}
  \label{fig:rg_4xlr}
\end{figure}

\paragraph{Results.}
Table~\ref{tab:rg_4xlr} and Fig.~\ref{fig:rg_4xlr} show a sharp separation in stability.
CREMA stays monotonic throughout, reaching $85.5\%$ at step $48$ ($+3.6\pm1.3$ points over CISPO + RR, $z=2.8$), $90.0\%$ at step $96$ ($+36.8\pm1.7$ points, $z=21.4$), and $93.2\%$ at step $200$ with $96.7\%$ of attempts terminating normally ($+46.1\pm1.6$ points over CISPO + RR, $z=28.2$).
CREMA without the KL baseline tracks closely behind, reaching $84.2\%$ at step $48$, $89.2\%$ at step $96$, and $91.0\pm0.8\%$ at step $200$ ($98.7\%$ terminated; $+43.9\pm1.7$ points over CISPO + RR, $z=26.5$, while trailing full CREMA by $2.2\pm1.0$ points, $z=2.3$).

The $2\times 2$ ablation shows that both score centring and the local KL penalty are necessary.
Removing the KL penalty (SC only) leaves Path Star at $0\%$ and drops step-$200$ Pass@1 to $63.5\pm1.6\%$ ($79.4\%$ terminated), trailing CREMA by $29.7\pm1.6$ points ($z=18.3$) and CREMA without the KL baseline by $27.5\pm1.6$ points ($z=16.7$).
Removing score centring collapses training even with the KL penalty: REINFORCE + KL falls to $18.8\%$ at step $48$ and $1.4\pm0.3\%$ at step $96$ ($8.0\%$ terminated), while plain REINFORCE collapses to $0.1\%$ at step $48$ and $0.0\%$ at steps $96$ and $200$ ($0.6\%$ terminated).
CISPO + RR reaches $81.8\%$ at step $48$, then degrades to $53.3\%$ at step $96$ ($59.1\%$ terminated) and $47.1\%$ at step $200$ ($73.7\%$ terminated; Path Star collapses to $0\%$).

\section{Related work}
\label{sec:related}

\paragraph{Score centring and KL penalties.}
Marek and Ryabinin~\cite{2609.20807} introduce score centring and show that it cancels the drift caused by trainer--generator mismatch.
Han and Hu~\cite{2610.22263} interpret both baselines and score centring as estimators of the covariance between reward and score, as in Eq.~\eqref{eq:sc}.
The asynchronous GRPO trainer in TRL~\cite{trl} uses score centring by default.
Marek~\cite{marek} also inferred that Thinking Machines' StableReinforce uses score centring. Its documentation~\cite{tinker} describes a sampler--learner KL penalty enabled by default.
Zhang~\cite{zhang}, Regularized Score Centering~\cite{2611.21791} and Drift and Distance~\cite{2612.21267} combine score centring with a KL penalty towards the sampler.
REINFORCE-K~\cite{2612.27713} uses a sampler KL with importance sampling.
Sequence-level score centring~\cite{2612.02448} extends the correction to sequence-level importance ratios.

The closest token-level method is KLPO~\cite{klpo}, which anchors the KL at the sampler and fits the resulting log-ratio optimality condition by least squares.
Its token-level loss is proportional to the sampler variance of a reward-minus-log-ratio coefficient, and its gradient is a score-centred update~\cite[Eq.~4.9]{klpo}.
KLPO is a theoretical proposal: it reports no experiments and lists large-scale empirical evaluation as future work, and we're not aware of any follow-up that has evaluated it.
For CREMA the reference is separate.
To see why this matters, consider an asynchronous batch containing responses sampled at different times.
With a sampler anchor, each response pulls the trainer towards a different checkpoint, and the generator's numerical approximations enter the KL if we use its recorded probabilities.
With an EMA reference, every response in the update shares the same anchor, evaluated in the trainer.
We choose its decay independently of the distribution of rollout ages.
For a given reference, the generator affects the target only through its continuation values.

\paragraph{KL-regularised RL as distribution matching.}
At the sequence level, the KL-regularised objective is maximised by the reference tilted by the reward.
This observation underlies the interpretation of RL with a KL penalty as variational inference~\cite{2205.11275}, fine-tuning by distribution matching~\cite{2012.11635,2206.00761} and DPO~\cite{2305.18290}.
The same Gibbs form appears in MPO~\cite{1806.06920}.
It's much less obvious what the target is at the token level.
If the KL goes into the return, the sequence-level target factorises into tokens, each tilted by a soft action value, as in control as inference~\cite{1805.00909}, soft Q-learning~\cite{1704.06440} and the token-level interpretation of DPO~\cite{2404.12358}.
But a soft action value is computed under the tilted policy itself, so it isn't something we can estimate from a stale generator's samples.
And with a local KL penalty, as here, the penalties at later tokens never reach earlier choices, so there's no sequence-level objective to factorise.
Our target, $T_\base$, sidesteps both problems by fixing who finishes the response: it tilts the reference by the generator's ordinary action values, which a single continuation estimates without bias.

\paragraph{Where the KL goes.}
Putting a per-token KL penalty into the reward goes back to KL-control for sequence models~\cite{1611.02796}.
It is common in RLHF~\cite{1909.08593,2009.01325,2203.02155,2204.05862}, including Llama~2~\cite{2307.09288}, T\"ulu~3~\cite{2411.15124} and REINFORCE++~\cite{2501.03262}.
GRPO~\cite{2402.03300} puts the penalty in the loss, as we do.
Kimi k1.5~\cite{2501.12599} adds a squared sequence-level log-ratio to the loss, measured against the previous iterate.
Appendix~\ref{sec:two_kls} compares the two placements using Schulman's K1/K2/K3 terminology~\cite{schulman}.
Tang and Munos~\cite{2506.09477} and Liu et al.~\cite{2510.01555} analyse the gradients of KL estimators.
ZCPO~\cite{2610.12161} centres a measure of KL within a group of responses, a sequence-level relative of the KL centring in Sec.~\ref{sec:kl_baseline}.

\paragraph{Regression and log-variance objectives.}
Our objective is a variance of log importance weights at each prefix, as in VarGrad~\cite{2010.10436} and the log-variance divergence~\cite{2005.05409}.
Reweighted wake-sleep~\cite{1406.2751} also uses importance weights to match distributions.
The GFlowNet trajectory balance objective~\cite{2201.13259} fits a log-ratio condition off-policy. Whitammer et al.~\cite{2210.00580} relate its on-policy gradient to a KL gradient, and Hu et al.~\cite{2310.04363} use it to fine-tune LLMs.
Path consistency learning~\cite{1702.08892} similarly fits a soft consistency condition off-policy by least squares.
DRO~\cite{2405.19107}, REBEL~\cite{2404.16767}, SPPO~\cite{2405.00675} and Kimi k1.5 fit scaled log-ratios to rewards or reward differences.

GVPO~\cite[Eq.~9 and Theorem~3.2]{2504.19599} gives the response-level analogue of our variance objective and separates the sampling distribution from the reference.
It shows that the optimal response distribution is unchanged when the sampler covers the reference's support.
Here we work at a single prefix and use one sampled continuation to estimate the action value. Changing the continuation policy can therefore change the target.

\paragraph{Off-policy corrections.}
PPO~\cite{1707.06347} and CISPO~\cite{2506.13585} clip importance ratios, and TOPR~\cite{2503.14286} tapers them.
Routing replay~\cite{2510.11370} keeps MoE routing consistent between generator and trainer.
CREMA uses neither correction.

\clearpage
\appendix

\section{Why not put the KL into the reward?}
\label{sec:two_kls}

Throughout the paper we use the token-level KL penalty.
The alternative is a sequence-level KL.
Maximising $\E_{\Qt}[r]-\lambda\KL(\Qt\|\PP)$ over distributions over whole responses is equivalent to minimising the reverse KL to
\begin{align}
 \label{eq:target}
 \Qs_{\rm seq}(y|x)=\frac{\PP(y|x)e^{r(y;x)/\lambda}}{Z_{\rm seq}(x)}.
\end{align}
The score-function gradient then gives a single coefficient for every token in response $k$,
\begin{align}
 \label{eq:kl_in_reward}
 c_k=r_k-\lambda\Delta_k,\qquad
 \Delta_k=\log\frac{\Qt(y_k|x)}{\PP(y_k|x)}=\sum_t\delta_{k,t},
\end{align}
where $\delta_{k,t}$ and $\ell_{k,t}$ are the log-ratio and policy log-probability at token $t$ of response $k$.
So the KL goes into the reward.
In classic RLHF with PPO~\cite{1909.08593,2009.01325,2203.02155}, each token's return includes the KL penalties at that token and all subsequent tokens.
REINFORCE++~\cite{2501.03262} does the same, and this is an option in verl~\cite{verl}.
GRPO~\cite{2402.03300} puts the penalty in the loss, as we do.
The chain rule expresses the sequence KL as an expected sum of local KLs.
Holding the prefix distribution fixed when differentiating drops a term that can favour prefixes where it is easy to agree with the reference.

\subsection{The two KLs are the same quantity}

Suppose the response is just two tokens long, $y_1$ and $y_2$ (we'll drop the prompt, $x$).
Write $\mathrm{KL}_1$ for the KL between the two models' distributions over the first token, and $\mathrm{KL}_2(y_1)$ for the KL between their distributions over the second token, given the first.
By the chain rule for KL,
\begin{align}
  \KL\left(\Qt(y_1,y_2)\|\PP(y_1,y_2)\right)
  &= \E_{\Qt}\left[\log\frac{\Qt(y_1,y_2)}{\PP(y_1,y_2)}\right]\\
  &= \E_{\Qt}\left[\log\frac{\Qt(y_1)}{\PP(y_1)} + \log\frac{\Qt(y_2|y_1)}{\PP(y_2|y_1)}\right]\\
  &= \mathrm{KL}_1 + \E_{y_1\sim\Qt}\left[\mathrm{KL}_2(y_1)\right].
\end{align}
Thus the sequence-level KL equals the expected sum of the per-token KLs.

\subsection{What do we hold fixed when we differentiate?}

The expectation in the last line depends on $\theta$.
As well as determining the next-token distribution at any given prefix, $\theta$ determines \emph{which prefixes we visit in the first place}.
So we get two terms,
\begin{align}
  \label{eq:local_steering}
  \nabla_\theta \KL(\Qt\|\PP)
  &= \underbrace{\nabla_\theta \mathrm{KL}_1 + \E_{y_1\sim\Qt}\left[\nabla_\theta \mathrm{KL}_2(y_1)\right]}_{\text{local term}}
  + \underbrace{\E_{y_1\sim\Qt}\left[\mathrm{KL}_2(y_1)\,\nabla_\theta\log\Qt(y_1)\right]}_{\text{steering term}}.
\end{align}
The terms have different effects on the policy.
\begin{center}
\begin{tabular}{lp{10.2cm}}
  \toprule
  & Under gradient descent, this term says \ldots\\
  \midrule
  Local term & ``Given the prefix I'm at, move my next-token distribution towards the reference.''\\
  Steering term & ``Choose tokens that lead to prefixes where I'll agree with the reference.''\\
  \bottomrule
\end{tabular}
\end{center}
The steering term is a REINFORCE gradient.
We're giving the first token a ``reward'' of \emph{minus the KL at the second token}.

The same thing happens for longer responses.
Writing $\mathrm{KL}_t(y_{<t})$ for the KL between the two next-token distributions at prefix $y_{<t}$, the steering term becomes
\begin{align}
  \text{steering term} = \E_{\Qt(y|x)}\left[\sum_s \nabla_\theta \log \Qt(y_s|x, y_{<s}) \underbrace{\sum_{t > s} \mathrm{KL}_t(y_{<t})}_\text{KL-to-go}\right],
\end{align}
so each token gets credit for all the KL that comes after it.

\paragraph{Which gradient does each implementation give us?}
On-policy, $\Delta_k\nabla\log\Qt(y_k|x)$ in Eq.~\eqref{eq:kl_in_reward} estimates the full KL gradient.
To see which bits it contains, expand it as $\sum_t\sum_s\delta_{k,t}\nabla\ell_{k,s}$.
The $t=s$ terms give the local term, the $t>s$ terms give the steering term, and the $t<s$ terms average to zero (the future can't affect the past).
Differentiating K2 at each sampled token gives just the $t=s$ terms.
(Other token-level penalties can have different local gradients. K1 does nothing in expectation, and K3, as in GRPO, gives the local forward KL. What they share is that a later penalty never directly reinforces an earlier choice.)
We'll call these two ways of treating the KL \emph{prefix steering} and \emph{fixed prefixes}.

\subsection{Where does the steering term take us?}
\label{sec:steering_example}

The steering term pushes us towards prefixes where we'll agree with the reference.
So where might two LLMs find it particularly easy to agree on what comes next?
One worrying possibility is a repetition loop.
Once you're repeating the same block of text, both $\Qt$ and $\PP$ can be almost certain of what comes next, so you can generate thousands of tokens and incur hardly any KL.
When the model is doing interesting reasoning, it may use things the reference hasn't learnt, so it can incur some KL at many tokens.
Does the steering term really prefer the loop?

\begin{center}
\begin{tikzpicture}[
  every node/.style={font=\small, align=center},
  box/.style={draw, rounded corners, inner sep=4pt}]
  \node[box] (s) at (0,0) {start};
  \node[box] (t) at (-3,-1.4) {\texttt{think}};
  \node[box] (l) at (3,-1.4) {\texttt{loop}};
  \node (tt) at (-3,-3) {interesting reasoning, $T$ more tokens\\KL $=\kappa$ per token};
  \node (ll) at (3,-3) {repetition, $T$ more tokens\\KL $\approx 0$ per token};
  \draw[->] (s) -- node[above left] {$\tfrac12$} (t);
  \draw[->] (s) -- node[above right] {$\tfrac12$} (l);
  \draw[->] (t) -- (tt);
  \draw[->] (l) -- (ll);
\end{tikzpicture}
\end{center}

Let's make that concrete.
Suppose the first token is either \texttt{think} or \texttt{loop}, with probability $1/2$ each under $\PP$, and the policy has first-token logit $a$, so $\Qt(\texttt{loop}) = \sigma(a)$.
After \texttt{loop}, we get $T$ tokens of repetition, with zero KL.
After \texttt{think}, we get $T$ tokens of reasoning, each with KL $\kappa$.
The later tokens' conditional distributions don't depend on $a$.
Then,
\begin{align}
  \KL\left(\Qt\|\PP\right) = \mathrm{KL}_1(a) + \left(1 - \sigma(a)\right) T \kappa.
\end{align}
At $a = 0$, the policy agrees perfectly with the reference about the first token, so $\mathrm{KL}_1$ is at its minimum, and the local term is zero.
But the steering term is
\begin{align}
  \frac{\partial}{\partial a}\left(1 - \sigma(a)\right)T\kappa = -\frac{T\kappa}{4}.
\end{align}
With $T = 1{,}000$ and $\kappa = 0.01$, that's $10$ nats of KL after \texttt{think}, zero after \texttt{loop}, and a gradient of $-2.5$ on $a$.
In this example, gradient descent on the KL with prefix steering \emph{increases} the probability of looping, at a rate proportional to the length of the reasoning trace, even though the policy already agrees perfectly with the reference about the choice.
The KL with fixed prefixes has zero gradient on $a$. The only token whose distribution depends on $a$ is the first one, and there, the two models already agree.

In other words, there are two ways of reducing $(1-\sigma(a))T\kappa$.
We can change what we do once we've decided to think (reduce $\kappa$), or we can think less often (increase $a$).
The KL with prefix steering gives us a gradient for doing both.
The KL with fixed prefixes only does the first.

This isn't a bug in the estimator.
If you ask for a policy whose \emph{sequences} are close to the reference, one way to get that is to spend as much time as possible in places where being close to the reference is easy.

\section{Approximating the mean score from the top few probabilities}
\label{sec:approx_sc}

Suppose the generator only sends the probabilities of its top $k$ tokens, $S$.
Following Marek and Ryabinin~\cite[App.~A.1]{2609.20807}, keep these probabilities and share out the remaining mass over the other tokens, $L$, in proportion to the trainer's probabilities,
\begin{align}
 \widehat\base(a|h)&=
 \begin{cases}
   \base(a|h) & a\in S,\\
   \base(L|h)\,\Qt(a|h)/\Qt(L|h) & a\in L,
 \end{cases}
\end{align}
and centre the score using $\widehat g_\theta=\E_{\widehat\base}[g_\theta]$ in place of $\bar g_\theta$.
As $\widehat g_\theta$ doesn't depend on the sampled token, the error in the expected update is
\begin{align}
 \E[R(g_\theta-\widehat g_\theta)\mid h]-\E[R(g_\theta-\bar g_\theta)\mid h]
 =\E[R\mid h]\big(\bar g_\theta(h)-\widehat g_\theta(h)\big),
\end{align}
where $R$ is the coefficient multiplying the score, held the same on both sides.
For the logits, $\bar g-\widehat g=\base-\widehat\base$, which is exactly zero on the top $k$ tokens, and $\|\base-\widehat\base\|_1=\base(L|h)\,\|\base(\cdot|L,h)-\Qt(\cdot|L,h)\|_1$.
So the approximation is good if there's little probability in the tail, or if the two models agree on the relative probabilities within it.

\section{How much does a stale continuation cost?}
\label{sec:gap}

Suppose we fit the stale target, $T_\base$, perfectly.
How much worse off are we than if we'd fitted $T_\Q$, using the current policy's continuations?
Write $J_\Q(\Qt)=\E_{\Qt}[U_\Q(h,a)]-\lambda\KL(\Qt(\cdot|h)\|\PP(\cdot|h))$ for the local objective at this prefix using the current continuations, and similarly $J_\base$.
By Eq.~\eqref{eq:objective}, $J_\Q(\Qt)=\lambda\log Z_\Q-\lambda\KL(\Qt\|T_\Q)$ for any next-token distribution, so the loss from using the stale target is
\begin{align}
 J_\Q(T_\Q)-J_\Q(T_\base)=\lambda\KL(T_\base\|T_\Q).
\end{align}
To bound it, use $J_\Q(\Qt)=J_\base(\Qt)+\E_{\Qt}[D]$, with $D(a)=U_\Q(h,a)-U_\base(h,a)$,
\begin{align}
 J_\Q(T_\Q)-J_\Q(T_\base)
 &=\underbrace{J_\base(T_\Q)-J_\base(T_\base)}_{\leq 0\text{, as }T_\base\text{ maximises }J_\base}
    +\E_{T_\Q}[D]-\E_{T_\base}[D]
 \leq \max_a D(a)-\min_a D(a).
\end{align}
For rewards in $[0,1]$, $|D(a)|$ is at most the total variation distance between $\Q(\cdot|ha)$ and $\base(\cdot|ha)$, the two distributions over the rest of the response.
So if that distance is at most $\epsilon$ for every token, the loss is at most $2\epsilon$.
This bounds a single decision with a common reference. It doesn't bound the effect of updating all the conditionals together.

\section{Reproducing the small examples}
\label{sec:checks}

\texttt{check\_variance\_gradient.py} checks the gradient identity in Proposition~\ref{prop:sgd} numerically, comparing the exact expected update with a finite-difference gradient of $\mathcal L$, for a softmax policy whose parameters are shared across prefixes.
\texttt{check\_baselines.py} computes the table in Sec.~\ref{sec:kl_baseline}.
\texttt{check\_claims.py} includes the loop example in App.~\ref{sec:two_kls}.

\end{document}